\documentclass{article}

\PassOptionsToPackage{sort&compress}{natbib}

\usepackage[final]{corl_2026} %
\usepackage{graphicx}

\title{SLEEVE: Robot-Gated Interventions from\\ Critic Value Trends in Reinforcement Learning}

\author{
  Karyna Volokhatiuk,\,
  Miguel Angel Rogel Garcia,\,
  Nicholas A. Rhinehart,\,
  Jonathan Kelly \\[0.75mm]
  Institute for Aerospace Studies, University of Toronto, Toronto, Canada\\[-1mm]
}

\begin{document}
\maketitle

\noindent\textbf{Introduction.}
\looseness=-1
In reinforcement learning (RL) from demonstrations, training a policy on a real robot often involves unproductive exploration in parts of the state space.
One way to mitigate this problem is through human intervention.
An operator can take over mid-episode to help the robot make progress, then return control to the policy to complete the task.
Such interventions can be human-gated~\cite{chen2025conrft,luo2025hilserl,kelly2019hgdagger}, where the operator decides when to step in, or robot-gated~\cite{menda2019ensembledagger,lee2025diffdagger,bire2025rnddagger,zhang2017safedagger,hoque2021lazydagger,cai2025aim,hoque2021thriftydagger,gokmen2023bcva,agia2024sentinel,thananjeyan2021recoveryrl,li2026farl,xie2022paint,deng2026uniintervene,chen2020arld,chen2023arldsac,hou2024early,liu2026autoserl}, where the robot decides when to ask for help.
Human gating requires the operator to watch the entire training run, whereas robot gating requires attention only when an intervention is requested.
Most existing robot-gated methods have been developed for imitation learning (IL)~\cite{menda2019ensembledagger,lee2025diffdagger,bire2025rnddagger,zhang2017safedagger,hoque2021lazydagger,cai2025aim,hoque2021thriftydagger,gokmen2023bcva,agia2024sentinel}, or use a separate model to decide when to intervene~\cite{bire2025rnddagger,zhang2017safedagger,hoque2021lazydagger,cai2025aim,hoque2021thriftydagger,thananjeyan2021recoveryrl,li2026farl,xie2022paint,gokmen2023bcva,deng2026uniintervene}.
We propose SLEEVE (SLopE-based Evaluation of Value Estimates), a robot-gated method that applies linear regression to estimate the temporal trend in the Q-values of the policy's actions over a sliding window.
A non-positive slope triggers a request for human help.
The intervention criterion uses the existing RL critic without requiring a separate model or additional training data.\footnote{ In this sense, RL has a DAgger up its SLEEVE.}
Across four simulated robosuite tasks and two real-world assembly tasks, SLEEVE matches or exceeds the success rate of human-gated fine-tuning on all but one task.
We ablate intervention timing, duration, and necessity, showing how each affects learning.

\noindent\textbf{Algorithm.}
We build on ConRFT~\cite{chen2025conrft}, a two-stage off-policy actor-critic method.
During the offline stage, the actor and the critic are pretrained on 20 to 30 demonstrations.
During the online stage, the models are fine-tuned while the policy interacts with the environment and a human takes over when needed.
We make the online stage robot-gated by using SLEEVE to trigger expert interventions.
At each environment step, we compute the Q-value of the policy's action and add it to a sliding window of the last $M$ Q-values in the current episode.
When the window is full, we use least-squares linear regression to estimate the slope of the Q-values over episode steps (Figure~\ref{fig:sleeve}a).
We interpret a positive slope as evidence of task progress and trigger an intervention when the slope is non-positive.
The intervention ends when the Q-value has returned to the highest Q-value reached so far in the episode, the intervention has lasted a minimum number of steps, and the slope is positive again.
Linear regression over the window reduces sensitivity to noise in individual Q-value estimates.
The intervention trigger depends only on the slope's sign and is therefore invariant to positive rescaling and constant offsets of the Q-values.
We tune only one hyperparameter, the window size $M$: shorter windows lead to faster responses, while longer windows reduce sensitivity to noise.
SLEEVE assumes that the critic's Q-values tend to rise along successful trajectories, which holds for any reward function that is positive at the goal and non-positive elsewhere, or zero at the goal and negative elsewhere.
ConRFT's reward is $+10$ at task completion and $-0.05$ otherwise.

\setlength{\textfloatsep}{6pt plus 2pt minus 2pt}
\newsavebox{\panelbox}
\newcommand{\panel}[3]{\sbox{\panelbox}{\includegraphics[#2]{#3}}%
  \usebox{\panelbox}\llap{\makebox[\wd\panelbox][l]{\raisebox{\dimexpr\ht\panelbox-7pt\relax}{\scriptsize\textbf{(#1)}}}}}

\begin{figure}[t]
\centering
\setlength{\tabcolsep}{0pt}
\begin{tabular}{@{}c@{\hspace{0.1in}}c@{}}
\begin{minipage}[t]{2.16in}\raggedright\panel{a}{width=\linewidth,trim=0 6 0 6,clip}{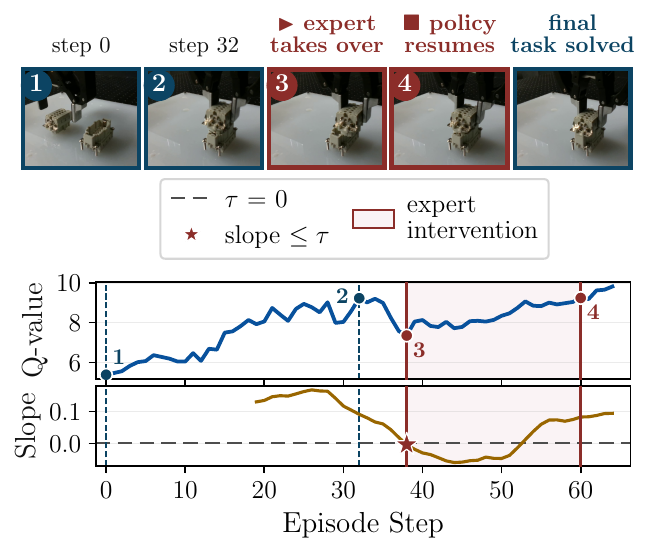}\end{minipage} &
\begin{minipage}[t]{3.24in}\raggedright\panel{b}{width=\linewidth,trim=0 6 0 6,clip}{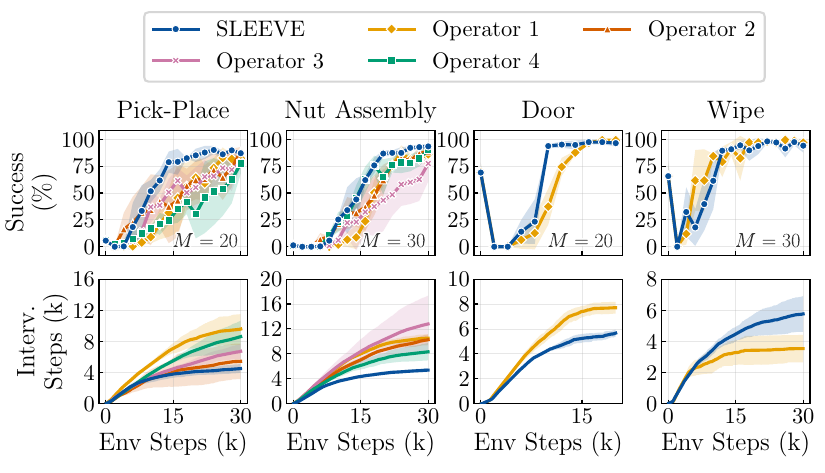}\end{minipage} \\[4pt]
\begin{minipage}[t]{2.16in}\centering\panel{c}{width=2.062in,trim=0 6 0 6,clip}{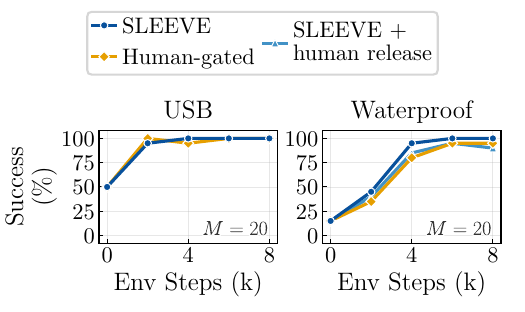}\end{minipage} &
\begin{minipage}[t]{3.24in}\raggedright\panel{d}{width=\linewidth,trim=0 6 0 6,clip}{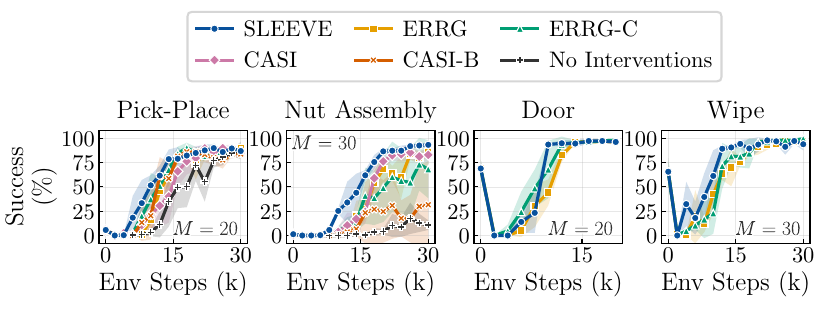}\end{minipage} \\
\end{tabular}
\caption{(a)~SLEEVE during one real-robot episode on the Waterproof task. (b)~Comparison with human gating in simulation. (c)~Comparison with human gating on the real robot. (d)~Comparison with other baselines in simulation. In (b) and (d), lines show means over three seeds and bands show one standard deviation; (c) shows results from a single seed. $M$ is SLEEVE's window size.}
\label{fig:sleeve}
\end{figure}

\noindent\textbf{Comparison with human gating.}
Figure~\ref{fig:sleeve}b compares SLEEVE with human-gated fine-tuning on four simulated robosuite tasks (Pick-Place, Nut Assembly, Door, Wipe).
Both methods use the same scripted expert for corrective actions; interventions are triggered by SLEEVE or by a human operator.
In human gating, the operator presses a key to switch control between the policy and the expert, whereas SLEEVE switches control automatically.
We evaluate success rate every 2,000 environment steps without any expert interventions.
Operator~1 ran all four tasks, and Operators~2--4 ran only Pick-Place and Nut Assembly.
SLEEVE matches or exceeds the success rates achieved with human gating on all tasks except Wipe, with fewer expert steps.
In the Wipe task, Operator~1 reaches a higher success rate with fewer expert steps, possibly because repeated wiping motions make task progress harder to infer from Q-values.
The human-gated results are less consistent than SLEEVE's, differing considerably between operators and across seeds.
On average, SLEEVE uses 17 to 53\% fewer expert steps on Pick-Place and 35 to 58\% fewer on Nut Assembly, depending on the operator.
Compared with Operator~1, SLEEVE uses 26\% fewer expert steps on Door but 63\% more on Wipe.
However, measuring expert steps underestimates the amount of effort saved, since in the human-gated setting, the operator must watch the entire run.
With SLEEVE, the operator is needed for only 15 to 28\% of the environment steps.
On the real robot, we compare SLEEVE with the human-gated baseline on two NIST Task Board 1 insertion tasks (USB Insertion and Waterproof Connector), where a human provides the demonstrations and interventions (Figure~\ref{fig:sleeve}c).
SLEEVE reaches success rates comparable to the human-gated baseline on both tasks, using 31\% fewer expert steps on USB Insertion but 10\% more on Waterproof Connector.
When the waterproof connector slips during insertion, the expert must regrasp it.
The Q-value then remains below its previous peak until insertion is nearly complete, delaying the return of control to the policy.
When we allow the operator to end an intervention early (SLEEVE with human release), SLEEVE uses 5\% fewer expert steps than the human-gated baseline on the Waterproof Connector task.

\noindent\textbf{Timing, duration, and necessity.}
In simulation, we compare SLEEVE with five baselines to assess intervention timing, duration, and necessity, using the scripted expert whenever interventions occur.
Two empirical random robot-gated baselines (ERRG and ERRG-C) match the frequency and duration of SLEEVE's interventions but randomize their timing.
ERRG uses statistics from the full training run, whereas ERRG-C recomputes them every 2,000 environment steps.
Both use approximately as many expert steps as SLEEVE.
Two complete-after-start baselines (CASI and CASI-B) use SLEEVE's trigger but let the expert finish the episode once an intervention begins.
CASI-B caps the number of expert steps at the number used by SLEEVE.
We also train without interventions during the online stage (No Interventions).
The random baselines run on all four tasks and the other three baselines on Pick-Place and Nut Assembly only (Figure~\ref{fig:sleeve}d).
The random baselines learn more slowly than SLEEVE, although some reach similar final success rates.
Comparable expert-step budgets suggest that intervention timing affects learning speed.
CASI and CASI-B improve more slowly and reach a lower final success rate on both Pick-Place and Nut Assembly, even though CASI uses 2.3 and 1.7 times as many expert steps as SLEEVE, respectively.
On these tasks, returning control to the policy before the episode ends produces better learning results than letting the expert finish.
Without interventions, the final success rate on Pick-Place is similar, but the policy performs much worse earlier in training.
On Nut Assembly, the policy barely improves during training.

\bibliography{main}

@inproceedings{chen2025conrft,
  author = {Chen, Y. and Tian, S. and Liu, S. and Zhou, Y. and Li, H. and Zhao, D.},
  title = {{ConRFT}: A Reinforced Fine-Tuning Method for {VLA} Models via Consistency Policy},
  booktitle = {Robotics: Science and Systems XXI (RSS)},
  address = {Los Angeles, CA, USA},
  year = {2025},
  doi = {10.15607/RSS.2025.XXI.019}
}

@article{luo2025hilserl,
  author = {Luo, J. and Xu, C. and Wu, J. and Levine, S.},
  title = {Precise and Dexterous Robotic Manipulation via Human-in-the-Loop Reinforcement Learning},
  journal = {Science Robotics},
  volume = {10},
  number = {105},
  pages = {eads5033},
  year = {2025},
  doi = {10.1126/scirobotics.ads5033}
}

@inproceedings{kelly2019hgdagger,
  author = {Kelly, M. and Sidrane, C. and Driggs-Campbell, K. and Kochenderfer, M. J.},
  title = {{HG-DAgger}: Interactive Imitation Learning with Human Experts},
  booktitle = {2019 International Conference on Robotics and Automation (ICRA)},
  pages = {8077--8083},
  address = {Montreal, QC, Canada},
  year = {2019},
  doi = {10.1109/ICRA.2019.8793698}
}

@inproceedings{menda2019ensembledagger,
  author = {Menda, K. and Driggs-Campbell, K. and Kochenderfer, M. J.},
  title = {{EnsembleDAgger}: A {Bayesian} Approach to Safe Imitation Learning},
  booktitle = {2019 IEEE/RSJ International Conference on Intelligent Robots and Systems (IROS)},
  pages = {5041--5048},
  address = {Macau, China},
  year = {2019},
  doi = {10.1109/IROS40897.2019.8968287}
}

@inproceedings{lee2025diffdagger,
  author = {Lee, S.-W. and Kang, X. and Kuo, Y.-L.},
  title = {{Diff-DAgger}: Uncertainty Estimation with Diffusion Policy for Robotic Manipulation},
  booktitle = {2025 IEEE International Conference on Robotics and Automation (ICRA)},
  pages = {4845--4852},
  address = {Atlanta, GA, USA},
  year = {2025},
  doi = {10.1109/ICRA55743.2025.11127730}
}

@inproceedings{bire2025rnddagger,
  author = {Bir{\'e}, E. and Kobanda, A. and Denoyer, L. and Portelas, R.},
  title = {Efficient Active Imitation Learning with Random Network Distillation},
  booktitle = {13th International Conference on Learning Representations (ICLR)},
  address = {Singapore},
  year = {2025},
  url = {https://openreview.net/forum?id=GFgn2LprFR}
}

@inproceedings{zhang2017safedagger,
  author = {Zhang, J. and Cho, K.},
  title = {Query-Efficient Imitation Learning for End-to-End Simulated Driving},
  booktitle = {Proceedings of the Thirty-First AAAI Conference on Artificial Intelligence},
  pages = {2891--2897},
  address = {San Francisco, CA, USA},
  year = {2017},
  doi = {10.1609/aaai.v31i1.10857}
}

@inproceedings{hoque2021lazydagger,
  author = {Hoque, R. and Balakrishna, A. and Putterman, C. and Luo, M. and Brown, D. S. and Seita, D. and Thananjeyan, B. and Novoseller, E. and Goldberg, K.},
  title = {{LazyDAgger}: Reducing Context Switching in Interactive Imitation Learning},
  booktitle = {2021 IEEE 17th International Conference on Automation Science and Engineering (CASE)},
  pages = {502--509},
  address = {Lyon, France},
  year = {2021},
  doi = {10.1109/CASE49439.2021.9551469}
}

@inproceedings{cai2025aim,
  author = {Cai, H. and Peng, Z. and Zhou, B.},
  title = {Robot-Gated Interactive Imitation Learning with Adaptive Intervention Mechanism},
  booktitle = {Proceedings of the 42nd International Conference on Machine Learning (ICML)},
  series = {Proceedings of Machine Learning Research},
  volume = {267},
  pages = {6243--6256},
  address = {Vancouver, BC, Canada},
  year = {2025},
  url = {https://proceedings.mlr.press/v267/cai25e.html}
}

@inproceedings{hoque2021thriftydagger,
  author = {Hoque, R. and Balakrishna, A. and Novoseller, E. and Wilcox, A. and Brown, D. S. and Goldberg, K.},
  title = {{ThriftyDAgger}: Budget-Aware Novelty and Risk Gating for Interactive Imitation Learning},
  booktitle = {Proceedings of the 5th Conference on Robot Learning},
  series = {Proceedings of Machine Learning Research},
  volume = {164},
  pages = {598--608},
  address = {London, United Kingdom},
  year = {2022},
  url = {https://proceedings.mlr.press/v164/hoque22a.html}
}

@inproceedings{gokmen2023bcva,
  author = {Gokmen, C. and Ho, D. and Khansari, M.},
  title = {Asking for Help: Failure Prediction in Behavioral Cloning through Value Approximation},
  booktitle = {2023 IEEE International Conference on Robotics and Automation (ICRA)},
  pages = {5821--5828},
  address = {London, United Kingdom},
  year = {2023},
  doi = {10.1109/ICRA48891.2023.10161004}
}

@inproceedings{agia2024sentinel,
  author = {Agia, Christopher and Sinha, Rohan and Yang, Jingyun and Cao, Ziang and Antonova, Rika and Pavone, Marco and Bohg, Jeannette},
  title = {Unpacking Failure Modes of Generative Policies: Runtime Monitoring of Consistency and Progress},
  booktitle = {Proceedings of the 8th Conference on Robot Learning},
  series = {Proceedings of Machine Learning Research},
  volume = {270},
  pages = {689--723},
  address = {Munich, Germany},
  year = {2025},
  url = {https://proceedings.mlr.press/v270/agia25a.html}
}

@article{thananjeyan2021recoveryrl,
  author = {Thananjeyan, B. and Balakrishna, A. and Nair, S. and Luo, M. and Srinivasan, K. and Hwang, M. and Gonzalez, J. E. and Ibarz, J. and Finn, C. and Goldberg, K.},
  title = {Recovery {RL}: Safe Reinforcement Learning with Learned Recovery Zones},
  journal = {IEEE Robotics and Automation Letters},
  volume = {6},
  number = {3},
  pages = {4915--4922},
  year = {2021},
  doi = {10.1109/LRA.2021.3070252}
}

@inproceedings{li2026farl,
  author = {Li, Huanyu and Lei, Kun and Zang, Sheng and Hu, Kaizhe and Liang, Yongyuan and An, Bo and Li, Xiaoli and Xu, Huazhe},
  title = {Failure-Aware {RL}: Reliable Offline-to-Online Reinforcement Learning with Self-Recovery for Real-World Manipulation},
  booktitle = {2026 IEEE International Conference on Robotics and Automation (ICRA)},
  pages = {6589--6596},
  address = {Vienna, Austria},
  year = {2026},
  doi = {10.1109/ICRA57385.2026.11697475}
}

@inproceedings{xie2022paint,
  author = {Xie, A. and Tajwar, F. and Sharma, A. and Finn, C.},
  title = {When to Ask for Help: Proactive Interventions in Autonomous Reinforcement Learning},
  booktitle = {Advances in Neural Information Processing Systems 35 (NeurIPS)},
  pages = {16918--16930},
  address = {New Orleans, LA, USA},
  year = {2022},
  doi = {10.52202/068431-1231}
}

@inproceedings{deng2026uniintervene,
  author = {Deng, H. and Gao, Y. and Lin, Y. and Liu, H. and Wu, Z. and Wang, Z.},
  title = {{UniIntervene}: Agentic Intervention for Efficient Real-World Reinforcement Learning},
  booktitle = {Proceedings of the 10th Conference on Robot Learning},
  address = {Austin, TX, USA},
  year = {2026},
  url = {https://arxiv.org/abs/2606.12372}
}

@article{chen2020arld,
  author = {Chen, S.-A. and Tangkaratt, V. and Lin, H.-T. and Sugiyama, M.},
  title = {Active Deep {Q}-Learning with Demonstration},
  journal = {Machine Learning},
  volume = {109},
  number = {9--10},
  pages = {1699--1725},
  year = {2020},
  doi = {10.1007/s10994-019-05849-4}
}

@inproceedings{chen2023arldsac,
  author = {Chen, M.-H. and Chen, S.-A. and Lin, H.-T.},
  title = {Active Reinforcement Learning from Demonstration in Continuous Action Spaces},
  booktitle = {AI \& HCI Workshop at the 40th International Conference on Machine Learning (ICML)},
  address = {Honolulu, HI, USA},
  year = {2023},
  url = {https://www.csie.ntu.edu.tw/%7Ehtlin/paper/doc/wsaihci23actreinforce.pdf}
}

@inproceedings{hou2024early,
  author = {Hou, M. and Hindriks, K. and Eiben, A. E. and Baraka, K.},
  title = {``{G}ive Me an Example Like This'': Episodic Active Reinforcement Learning from Demonstrations},
  booktitle = {Proceedings of the 12th International Conference on Human-Agent Interaction (HAI '24)},
  pages = {287--295},
  address = {Swansea, United Kingdom},
  year = {2024},
  doi = {10.1145/3687272.3688298}
}

@inproceedings{liu2026autoserl,
  author = {Liu, Yuwan and Yu, Hongze and Liu, Song and Wang, Yuhan and Zhang, Junge and Yang, Yaodong and Chen, Yuanpei and Zhang, Ceyao},
  title = {One Demonstration Is Enough for Real-World Robotic Reinforcement Learning},
  booktitle = {Computer Vision -- ECCV 2026},
  series = {Lecture Notes in Computer Science},
  volume = {17076},
  pages = {38--53},
  publisher = {Springer},
  address = {Malm{\"o}, Sweden},
  year = {2026},
  doi = {10.1007/978-3-032-37038-9_3}
}

\end{document}